# PASAR-3D: Skeleton-Guided Part-Level Reconstruction of Road Furniture from a Single Image

Xinhao Li[a,b,1], Li Yan[a,b,1], Hong Xie[a,b,*], Qiyang Zhang[c],
Wenfei Shen[a,b], Hengtong Shen[a,b], Jiang Song[a,b], Yaxuan Wei[a,b]

[a] *School of Geodesy and Geomatics, Wuhan University, Wuhan 430079, China*
[b] *Luojia Laboratory Hubei, Wuhan 430079, China*
[c] *Beijing University of Posts and Telecommunications, Beijing 100876, China*

## Abstract

Digital asset management and traffic simulation require accurate models of the geometry and connections of traffic signals, cameras, signs, and other components of road furniture. Limited space on city streets and occlusions make it difficult to capture small components from multiple viewpoints. Reconstruction from a single image is sensitive to depth ambiguity and variability in the generated shapes, and checking each part manually is costly. We present PASAR-3D for part-level 3D reconstruction from a single street-view image, manual masks of visible parts, and initial camera parameters. The rigid support structure constrains where each attachment can be mounted on a pole-and-arm skeleton. A geometric solver estimates the initial poses by jointly considering projection consistency, contact with the support surface, and clearance between neighboring attachments. A large language model agent compares the image with rendered views of the reconstruction and examines how neighboring attachments are mounted on the same support. It uses these observations to identify local defects and guide pose correction. To evaluate part geometry and relative mounting positions, we established a benchmark that links each part across a single street-view image, a 2D mask, and measured LiDAR data. We set the distance tolerance to 2% of the largest axis-aligned span of each installation’s reference point cloud. PASAR-3D achieved a mean part F-score of 55.67%, a gain of 21.14 percentage points over direct placement of the same initial parts.

[1] Xinhao Li and Li Yan contributed equally to this work and share first authorship.

[*] *Corresponding author:* Hong Xie (hxie@sgg.whu.edu.cn).
School of Geodesy and Geomatics, Wuhan University,
129 Luoyu Road, Hongshan District, Wuhan 430079, China.

*Other e-mail addresses:* lxh17866703382@163.com (X. Li), lyan@sgg.whu.edu.cn (L. Yan), qyzhang@bupt.edu.cn (Q. Zhang), 15505084554@163.com (W. Shen), shenht@whu.edu.cn (H. Shen), song_jiang@whu.edu.cn (J. Song), weiyaxuan@whu.edu.cn (Y. Wei).

# 1. Introduction

Detailed 3D models of road furniture support asset management and traffic simulation. The most prominent structural elements are the vertical pole and horizontal arms. Much smaller attachments, including traffic signal heads, cameras, and signs, regulate traffic, monitor road conditions, and guide road users. Asset inventories require each device to be identified individually (Liu et al., 2026). Assessing signal visibility in traffic simulations also requires information on where these devices are mounted, which way they face, and how they occlude one another. Detailed 3D representations must therefore capture both the geometry of individual devices and their spatial connections.

Street-view imagery offers extensive coverage for reconstructing road furniture across cities. Narrow streets, however, restrict the viewpoints available to survey vehicles, and adjacent images may have insufficient overlap (Djeghim et al., 2025). Trees, vehicles, and buildings can obscure individual attachments. Even when an installation appears in several consecutive frames, only one view may show a given attachment clearly. Recovering part geometry and spatial layout from a single existing street-view image could reduce the need for repeat surveys.

The slender supports, closely spaced attachments, and large differences in part size typical of road furniture make it difficult to preserve both local geometric detail and overall structural consistency. Whole-object methods such as TRELLIS and Hunyuan3D-2.1 generate the installation as a single object (Team Hunyuan3D et al., 2025; Xiang et al., 2025). In the high-mast example, adjacent housings merge into one surface. Generating parts separately (Chen et al., 2025; Lin et al., 2025; Yang et al., 2025) helps preserve local shape, but monocular depth and scale ambiguities allow different 3D layouts to produce nearly identical projections. After image layout optimization based on REPARO (Han et al., 2025), the side view in Fig. 1(a) still reveals a gap between a signal housing and the arm. Agreement in the image plane alone cannot establish whether the 3D structure is plausible.

Variability in generative reconstruction further complicates quality control. Generative models use shape priors to complete unseen regions (Chen et al., 2026), but the recovered geometry can vary with the image crop and random sampling. Different defects can thus produce similar assembly errors. A gap between a signal housing and an arm, for instance, may reflect an incomplete support structure or an error in the estimated depth of the housing. The arrangement and mounting of neighboring devices can help determine how to correct the error without displacing the housing by forcing it into contact. A fixed processing sequence offers little flexibility in choosing among corrections, whereas manual diagnosis, adjustment, and verification of each part are difficult to scale to an entire city.

Semantic reasoning and geometric estimation play complementary roles in this setting. Previous work has used rendering feedback to search for 3D editing operations and inverse rendering to assess scene understanding in vision-language models (Huang et al., 2024; Liu et al., 2025). Visual reasoning alone offers limited precision for estimating continuous pose parameters. The rigid connections common in road furniture provide geometric constraints on monocular depth. The orientation of the support surface, the location of contact, and the clearance between neighboring attachments jointly delimit the initial mounting region for each attachment.

We introduce PASAR-3D (Pole-and-Arm Skeleton for Agent-Assisted Reconstruction), a framework for single-image part-level 3D reconstruction. By relating viewing rays to support surfaces, PASAR-3D constrains the pose of each part to a feasible mounting configuration on the structure. A geometric solver jointly assembles parts using the pole-and-arm skeleton and image observations. A large language model (LLM) agent guides local pose corrections using feedback from rendered views and the mounting arrangements of neighboring parts. Existing benchmarks for road furniture offer limited measured ground truth at the part level. We therefore extended WHU-Infra3D (Liu et al., 2026) by establishing part-wise correspondences between single street-view images, pixel-level masks, and measured LiDAR point clouds. These correspondences provide an independent reference for assessing geometric fidelity and spatial layout.

We make three contributions.

1. PASAR-3D combines a geometric solver with an LLM-based agent for single-image 3D reconstruction. It separates the diagnosis of reconstruction errors and the choice of corrective actions from continuous geometric estimation. Geometric checks and feedback help keep local corrections consistent with the overall assembly.
2. We develop a joint assembly method guided by a pole-and-arm skeleton. Rigid support relationships constrain where each part can be mounted, reducing monocular depth ambiguity and improving structural consistency while preserving the geometric detail of individually generated parts.
3. To our knowledge, we are the first to develop a measurement-based benchmark for reconstructing and assembling the functional components of road furniture in 3D from a single image. We link individual parts across a street-view image, 2D masks, and measured LiDAR point clouds. Registering each installation as a whole and matching parts one to one allows us to quantify both the geometric fidelity of functional components and the accuracy of their relative mounting positions.

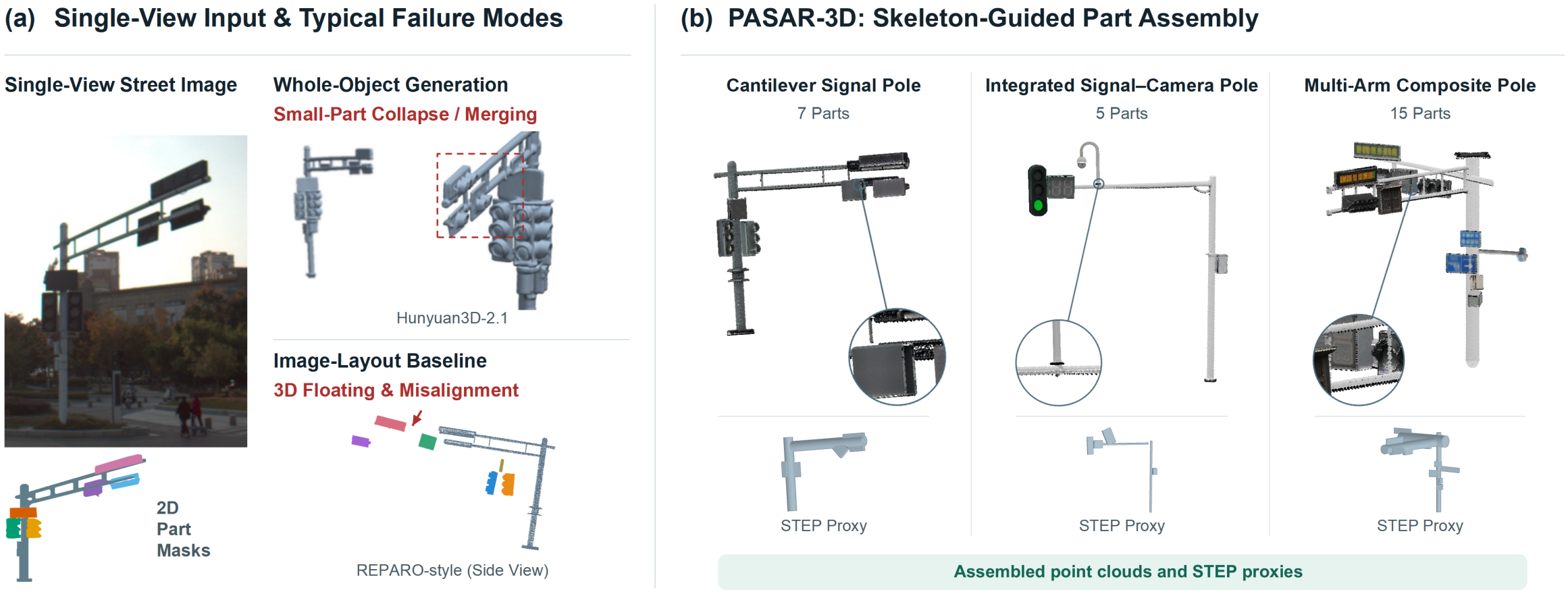

*Fig. 1.* Fused and detached attachments in single-image reconstruction. (a) Local defects in whole-object reconstruction and image layout optimization. (b) Skeleton-guided assemblies, connection details, and STEP models for three types of road furniture.

# 2. Related work

## 2.1. Road furniture data and part-level evaluation

Evaluating the placement of a signal head requires identifying the same device in a street-view image and a measured point cloud. WHU-Infra3D links panoramic imagery and mobile LiDAR point clouds to individual installations (Liu et al., 2026). SUM Parts provides semantic part labels for urban mesh faces and texture pixels (Gao et al., 2025). ArchiSet uses window masks and window-to-wall ratios to evaluate building façade reconstruction and editing (Yin et al., 2025). These resources do not directly link individual attachments in street-view images to their measured 3D geometry. We extended the instance associations in WHU-Infra3D by linking street-view masks to measured point clouds for individual parts.

## 2.2. Single-image generation and reconstruction of small parts

Whole-object models recover object geometry from an image (Li et al., 2026; Team Hunyuan3D et al., 2025; Xiang et al., 2025). When part sizes vary widely, a complete silhouette of an installation can conceal the fusion of adjacent luminaires. PartGen segments parts in multiple views of the whole object, completes occluded regions using object context, and reconstructs each part separately (Chen et al., 2025). PartCrafter uses a single image to jointly generate part meshes ready for assembly (Lin et al., 2025). Mask-guided structural planning in OmniPart (Yang et al., 2025) and dual volume packing in PartPacker (Tang et al., 2025) also provide distinct geometric representations for individual parts.

Given an image and an object mask, SAM 3D reconstructs geometry and appearance and predicts relative pose and scale (Chen et al., 2026). We use the parts reconstructed by SAM 3D as the starting point for geometric assembly.

## 2.3. Geometric assembly and scale recovery

Hierarchical relationships among 3D parts can inform their assembly poses (Du et al., 2024). REPARO reconstructs objects in a scene individually from one image and adjusts their translation and scale using differentiable rendering to compare appearance, predicted depth, image position, and semantic features (Han et al., 2025). REST3D organizes objects into a scene tree based on support relationships and refines their poses through physics simulation after geometric alignment (Ma et al., 2026). A luminaire may hang beneath an arm or be mounted on the side of a pole. We use the direction and surface geometry of the specific supporting segment to constrain each attachment’s orientation and contact location.

Monocular depth models can estimate metric depth for visible surfaces from a single image (Piccinelli et al., 2024). In our approach, the pole and arms constrain the relative depths of attachments. Recovering absolute scale still requires an external length reference. In Section 5.7, we supply the measured total height of each installation and evaluate the remaining dimensions to assess how accurately the reconstruction preserves proportions.

# 3. Skeleton-guided part-level 3D reconstruction

PASAR-3D first generates a point cloud for each part using SAM 3D (Fig. 2). The geometric solver assembles the parts using the pole-and-arm skeleton. The agent then identifies attachments that require attention and guides local corrections.

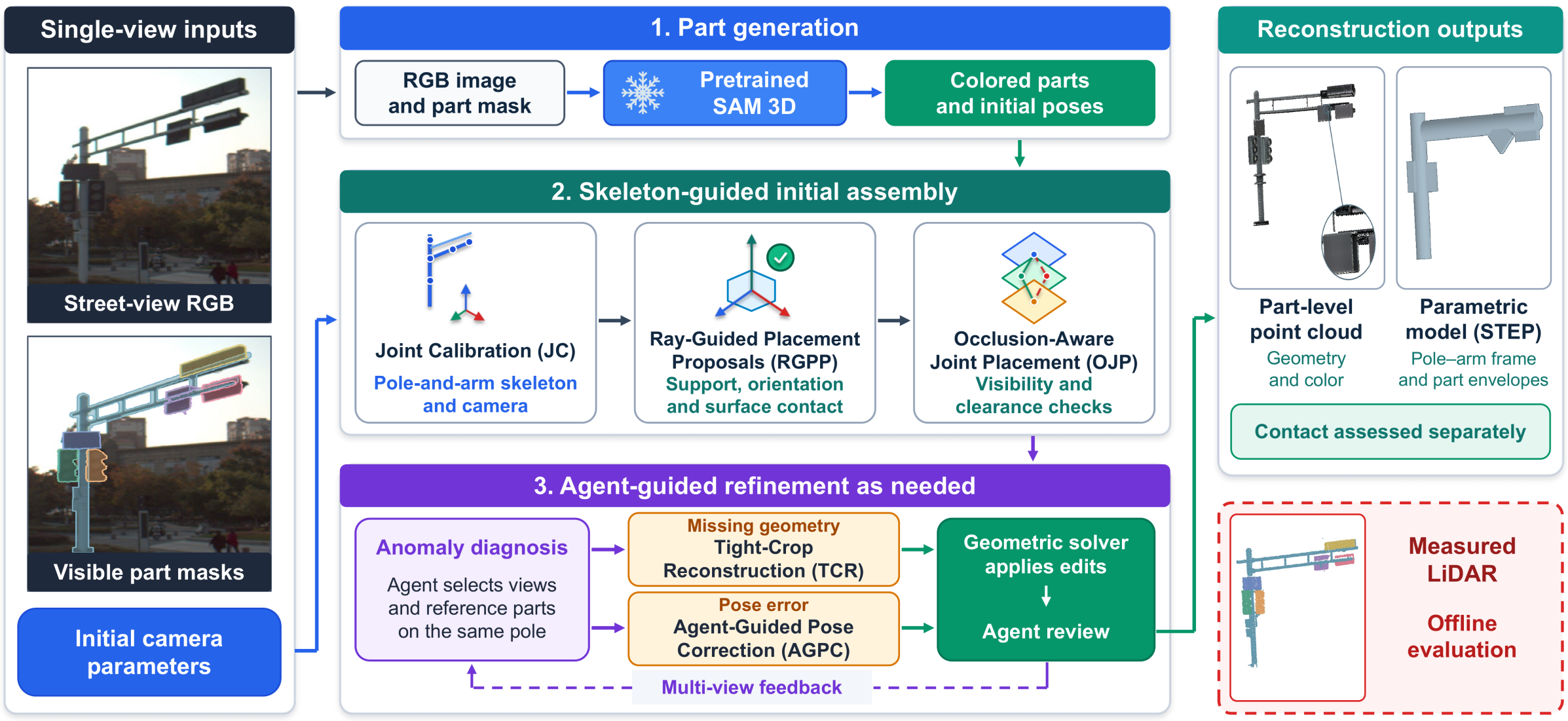

*Fig. 2.* Overview of PASAR-3D. The feedback loop illustrates the general procedure. Section 5.5 describes the deterministic replay of previously selected actions in the model comparison.

### 3.1. Part generation and assembly formulation

The inputs are a single undistorted street-view image $I$, manually annotated masks of the visible regions of individual parts, and initial camera parameters. The vertical pole and horizontal arms form the support structure. Functional attachments include signal heads, cameras, and signs. We run the pretrained SAM 3D model (Chen et al., 2026) once per part, supplying the full image and one part mask to obtain a colored point cloud, an initial pose, and a scale estimate for that part.

Direct placement at the predicted poses and scales yields an initial layout for the entire installation. Because the model estimates depth and scale separately for each part, a signal housing and an arm that touch in the image may be separated in 3D. Moving each housing independently onto the arm surface can place adjacent housings in the same mounting space. We therefore use the pole-and-arm skeleton as a common spatial reference. We first compute feasible poses on the supporting segment of each attachment, then select placements jointly to account for mutual occlusion and spacing.

Each support segment undergoes only rigid motion during assembly. For attachment $j$, let $M_j$ denote its visible mask and $\tilde{P}_j$ its original point cloud. The assembly parameters $c_j = (R_j, t_j, s_j)$ comprise a rotation matrix, a translation vector, and a uniform scale factor, with $s_j > 0$. The transformed point cloud in the skeleton coordinate frame is

$$\hat{P}_j = \{s_j R_j x + t_j \mid x \in \tilde{P}_j\}.$$

Let $j$ denote an attachment and $m_j$ its supporting segment. The set $\mathcal{C}_j(m_j)$ contains candidate poses and scales that bring the attachment into contact with this segment, keep penetration within tolerance, and maintain clearance from other segments. Let $A$ be the set of attachments assigned a pose during initial assembly. A feasible combination must satisfy

$$c_j \in \mathcal{C}_j(m_j), \quad j \in A, \qquad D(\hat{P}_i, \hat{P}_j) \geq \delta, \quad i, j \in A, \quad i < j.$$

Here, $D$ is the minimum distance between two attachment point clouds, $\delta = 0.004H$ is the minimum clearance, and $H$ is the solver length scale, normally set to the span of the reconstructed support structure (Supplementary Section S3). The geometric solver selects an initial assembly using the image observations and relationships among neighbors. The agent diagnoses local errors and guides pose correction using the original image and multiple rendered views of the reconstruction. Measured LiDAR point clouds are used only for offline evaluation.

## 3.2. Joint calibration of the skeleton and camera

An error in arm inclination affects the positions of an entire row of lights. For a given angular error, displacement increases with distance from the pole. Both arm pose and camera extrinsics determine where the arm appears in the image. Adjusting the arm alone to match its silhouette may separate it from the pole. Joint Calibration (JC) therefore uses the support silhouettes and the pole–arm joint to estimate arm pose and camera extrinsics together.

When the pole and arm are generated together, we separate them using changes in the radial distribution of points along the principal axis. We fit a centerline to each segment. For segment $m$, the axial direction and two orthogonal axes in the cross section define a local coordinate frame $F_m$. When the pole and arm are generated separately, we cast a ray from the camera center through the boundary between their masks. The point on the pole axis closest to this ray gives the estimated mounting height of the arm.

A point $Y$ in the skeleton frame has camera coordinates $X = RY + t$, where $R$ is the rotation matrix and $t$ the translation vector. For a single rigid support, we calibrate only the camera extrinsics. When the pole and arm are generated separately, we hold the intrinsic matrix $K$ fixed, restrict the search to a feasible region $\mathcal{B}_{\text{safe}}$ around the initial estimates and seek the arm pose $\Theta_{\text{arm}}$ and camera extrinsics. We summarize the geometric criteria for this branch as

$$\min_{(\Theta_{\text{arm}}, R, t) \in \mathcal{B}_{\text{safe}}} \mathcal{L}_{\text{reproj}} + \gamma \, \mathcal{L}_{\text{joint}}.$$

The reprojection term $\mathcal{L}_{\text{reproj}}$ measures the discrepancy between projected support silhouettes and their masks. The joint consistency term $\mathcal{L}_{\text{joint}}$ penalizes gaps and interpenetration where the arm meets the pole, with $\gamma$ denoting the relative weight of the two terms. In practice, the solver screens candidates using bidirectional projection distances, camera feasibility, and regularization of the arm parameters. It checks the joint and potential interference separately. We revert to the original parameters if the adjustment fails to improve the projection or introduces new interference. We assign an initial supporting segment $m_j$ by proximity between the projected segments and the attachment mask in the original image. Segment centerlines, cross-sectional parameters, and pole–arm joint geometry define a parametric model of the support structure. Each local frame constrains the mounting direction. Local surface features of the reconstructed point clouds determine the precise contact location.

## 3.3. Generating placement proposals from viewing rays and surface contact

Ray-Guided Placement Proposals (RGPP) use the viewing ray and local depth of the supporting segment to define the search region for each attachment. The geometric solver generates candidates within this region subject to contact and clearance constraints.

*Estimating mounting depth.* Let $X$ be the camera coordinates of a point on a signal housing and $\pi_K$ the pinhole projection. For a point in front of the camera,

$$\pi_K(\alpha X) = \pi_K(X), \qquad \alpha > 0, \quad X_z > 0.$$

Scaling the size and depth of the housing by the same factor about the camera center leaves every point at its original pixel. If the arm remains fixed, however, the gap between the housing and the arm changes. Contact with the support surface thus rules out some depths that yield identical projections. Scaling the entire installation preserves both projection and contact, so this constraint determines only relative scale.

We select points on the supporting segment that project into or near $M_j$ and use their median depth $z_j$ along the optical axis to estimate local depth. Let $q_j$ denote the homogeneous pixel coordinates of the mask centroid, with the last coordinate set to 1. Back-projecting this pixel to depth $z_j$ gives the search center in the skeleton frame,

$$b_j = R^\top (z_j K^{-1} q_j - t).$$

*Approach direction and displacement.* The viewing ray generally differs from the direction in which an attachment approaches the support. For a suspended signal housing, the street-view camera looks obliquely upward, whereas the housing approaches the arm almost vertically. We consider both signs of each cross-sectional axis and add the radial directions toward the segment axis from $b_j$ and from the camera center. We merge similar directions and denote the selected unit approach direction by $d_j$.

Occlusion can shift the mask centroid away from the projected center of the complete attachment. We take the coordinate-wise median $o_j$ of the original point cloud as the reference point. Relative to $b_j$, this point can move in the plane perpendicular to $d_j$ by a tangential offset $u_j$. It then moves along $d_j$ by a signed displacement $\lambda_j$. The translation vector is

$$t_j = b_j + u_j + \lambda_j d_j - s_j R_j o_j, \qquad u_j^\top d_j = 0.$$

We align the principal axes of the attachment with the axes of $F_m$ and take the alignment closest to the initial orientation as a reference. Rotations about the segment axis at 90° intervals yield candidate orientations. We also retain the initial orientation if it differs substantially from all candidates. For each orientation, we initialize the scale multiplier to the square root of the ratio of mask area to predicted visible projection area and search from coarse to fine over scale and tangential offset. Once $R_j$, $s_j$, and $u_j$ are fixed, placement reduces to solving for motion along $d_j$ with a single displacement parameter $\lambda_j$.

*Solving for the approach distance.* We project the attachment and segment point clouds onto a common grid perpendicular to $d_j$. In each jointly occupied cell, we measure the signed gap between facing surfaces along $d_j$. Positive values indicate separation and negative values indicate penetration. When the attachment moves along $d_j$ by $\lambda_j$, every gap decreases by $\lambda_j$, preserving the order of the gaps.

To accommodate local sampling errors, we allow penetration to exceed the tolerance $\tau_p$ in at most one cell. Penetration in any cell must remain at or below $2\tau_p$. Let the smallest and second-smallest initial gaps be $g_1$ and $g_2$, respectively. The former limits maximum penetration and the latter limits how many cells can exceed the tolerance. The upper bound on displacement is therefore

$$\lambda_{\max} = \min\{g_1 + 2\tau_p, g_2 + \tau_p\}.$$

If the clouds share only one cell, we set $g_2 = +\infty$. We discard candidates with no shared cells. We set $\tau_p = 0.004H$ and sample at intervals of $0.001H$ near first contact, the fifth percentile of the initial gaps, and the upper bound on displacement. We discard displacements above this bound.

*Assessing the extent of contact.* A corner of a signal housing may graze a support, giving a small nearest-point distance but very little contact. We examine the distribution of neighboring points on both surfaces using a contact distance threshold of $0.005H$. Surface contact requires at least 16 neighboring points on each side and a span of at least $0.01H$ along each of the two principal directions in the contact plane. A flat backplate against a cylindrical support may produce a narrow band of contact. In this case, we require at least three distinct neighboring points on the attachment and a maximum span on each side at least as large as the contact distance threshold. One further step along $d_j$ must violate the penetration constraint. For each attachment, we retain up to six candidates that differ in pose or scale and pass the contact and clearance checks.

## 3.4. Joint placement of attachments under occlusion

Adjacent signal housings can occlude one another in an image but must maintain sufficient clearance in 3D. Because each mask covers only the visible portion of a housing, Occlusion-Aware Joint Placement (OJP) compares the visible projections with their masks for combinations that satisfy the clearance requirement.

We represent attachments as graph nodes and connect pairs whose candidate locations are close or whose projections may occlude one another. We select at most one candidate per attachment, jointly within each connected component. For each feasible combination, we compare the depths of the supports and attachments at each pixel and remove occluded regions. For attachment $j$, this gives the visible region $V_j$. Denoting the other selections in the component by $c_{-j}$, we compute the intersection over union (IoU) between the visible projection and the mask as

$$\mathrm{IoU}_{\mathrm{vis},j}(c_j, c_{-j}) = \frac{|V_j(c_j, c_{-j}) \cap M_j|}{|V_j(c_j, c_{-j}) \cup M_j|}.$$

The individual score $S_j$ combines visible silhouette IoU, projected point coverage, centroid offset, and color similarity while accounting for contact extent, orientation, and scale. For combinations that meet the clearance requirement, a pairwise term $P_{ij}$ describes the spacing and directional relationship between neighbors. We penalize small separations. For neighboring attachments on the same arm with little occlusion, we reward consistent approach directions by assigning a negative term. We rank combinations by

$$\left( |A|, \quad \sum_{j \in A} S_j(c_j, c_{-j}) - \sum_{\substack{i,j \in A \\ i<j}} P_{ij}(c_i, c_j) \right).$$

We first maximize the number of attachments placed and break ties by score. For an isolated attachment, we favor candidates with surface contact that meet the orientation and projection requirements. We use branch-and-bound search for components with two to four attachments and approximate the solution by beam search with a width of 32 for larger components. We verify clearance using the full point clouds and recompute visible projections at the original image resolution to finalize the initial assembly. Attachments without a selected candidate retain their initial poses.

## 3.5. Agent-guided local correction

A gap between a signal housing and an arm can arise from an error in mounting depth or an incompletely generated bracket. After initial assembly, we flag attachments for review based on connection status and differences between the projection and mask in principal-axis orientation, centroid location, and silhouette.

*Rendered views and references on the same support.* The agent compares the street-view image with the initial projection and selects side views, views along the support axis, or close-ups of connections as needed. For example, the centroid of the projected silhouette of a vertically mounted signal head may lie near the mask centroid even when the long axis of the projection is nearly perpendicular to the principal axis of the mask. The position of the red light in the original image indicates which way to rotate the head. The agent can then select a correctly oriented head mounted in the same way on the same arm. Looking along the arm, it compares the backs of the two heads relative to the support surface to determine whether the depth also needs adjustment.

*Tight-Crop Reconstruction (TCR).* For attachments with missing or distorted geometry, we extract a square image crop around the mask, enlarge it, and use SAM 3D to regenerate the point cloud $\tilde{P}_j^{\mathrm{crop}}$. Let $b_w$ and $b_h$ be the width and height of the mask bounding box in the original image and $\overline{f}$ the mean focal length. We estimate the relative size of the attachment from local depth and focal length, then divide by the diagonal length $d_{\mathrm{OBB}}$ of the oriented bounding box of the regenerated point cloud to obtain the initial scale

$$s_{\mathrm{init}} = \frac{z_j\sqrt{b_w^2 + b_h^2}}{\overline{f}\, d_{\mathrm{OBB}}(\tilde{P}_j^{\mathrm{crop}})}.$$

We compare color distributions on the front and back of the regenerated point cloud to check for a reversed orientation. If the replacement loses contact with its support or introduces new interpenetration after reassembly, we retain the original part.

*Agent-Guided Pose Correction (AGPC).* For attachments with pose errors, the agent selects corrective actions on the initial assembly. The geometric solver executes these actions by adjusting orientation, correcting depth along the viewing ray, or aligning the projected centroid. Attachments with unchanged geometry retain their corrected poses. If TCR replaces an attachment, we keep the reference attachment and action sequence and recompute the transformations using the orientation, scale, and center of the new point cloud.

After correction, the agent checks the position of the target relative to the support and neighboring attachments from the original viewpoint and from the side. When the reconstructed arm ends prematurely, forcing contact would shift the housing inward. The agent can retain a pose consistent with the image and neighboring layout and record the gap at the end of the arm.

*Parametric representation.* Applying the estimated transformations to the original part point clouds yields an assembled 3D model that preserves geometric detail and color. We construct solids for the pole and arms from their centerlines, lengths, and cross-sectional dimensions. The oriented bounding box of each assembled attachment describes its position, orientation, and overall dimensions. We export the resulting parametric model in STEP format (Fig. 2). The point cloud and its parametric counterpart support detailed geometric representation and engineering modeling, respectively.

# 4. Data and evaluation

## 4.1. A benchmark for part-level 3D reconstruction of road furniture

Most evaluations of 3D road furniture models measure geometric agreement over an entire installation. Overall errors can obscure missing, fused, or misplaced functional components, particularly small ones. This limits the usefulness of such evaluations for quantifying the accuracy of monocular reconstruction at the part level.

We built a part-level benchmark for single-image 3D reconstruction of road furniture on WHU-Infra3D (Liu et al., 2026). We grouped devices that share a pole and arms into a single installation according to their structural and support relationships. For each installation, we annotated the pole, arms, signal heads, cameras, signs, and other parts at pixel level in one street-view image. We used the spatial correspondence between the image and LiDAR data to extract the installation from the city-scale point cloud. We then annotated the individual parts in 3D, linking each part in the image to a 2D mask and measured geometry (Fig. 3).

Following a preliminary evaluation of 16 installations, we retained 15 for subsequent comparisons. For the excluded installation (P061), LiDAR points from the lower section of the pole projected below the lower boundary of the image annotation. Reconstruction used manually annotated visible masks and initial camera parameters. For all 15 installations, we obtained the initial camera intrinsics from the records of support generation. We converted the normalized intrinsics stored with the original point map to pixel units using the input image width and height. We used the measured point clouds to establish part correspondences and for offline evaluation.

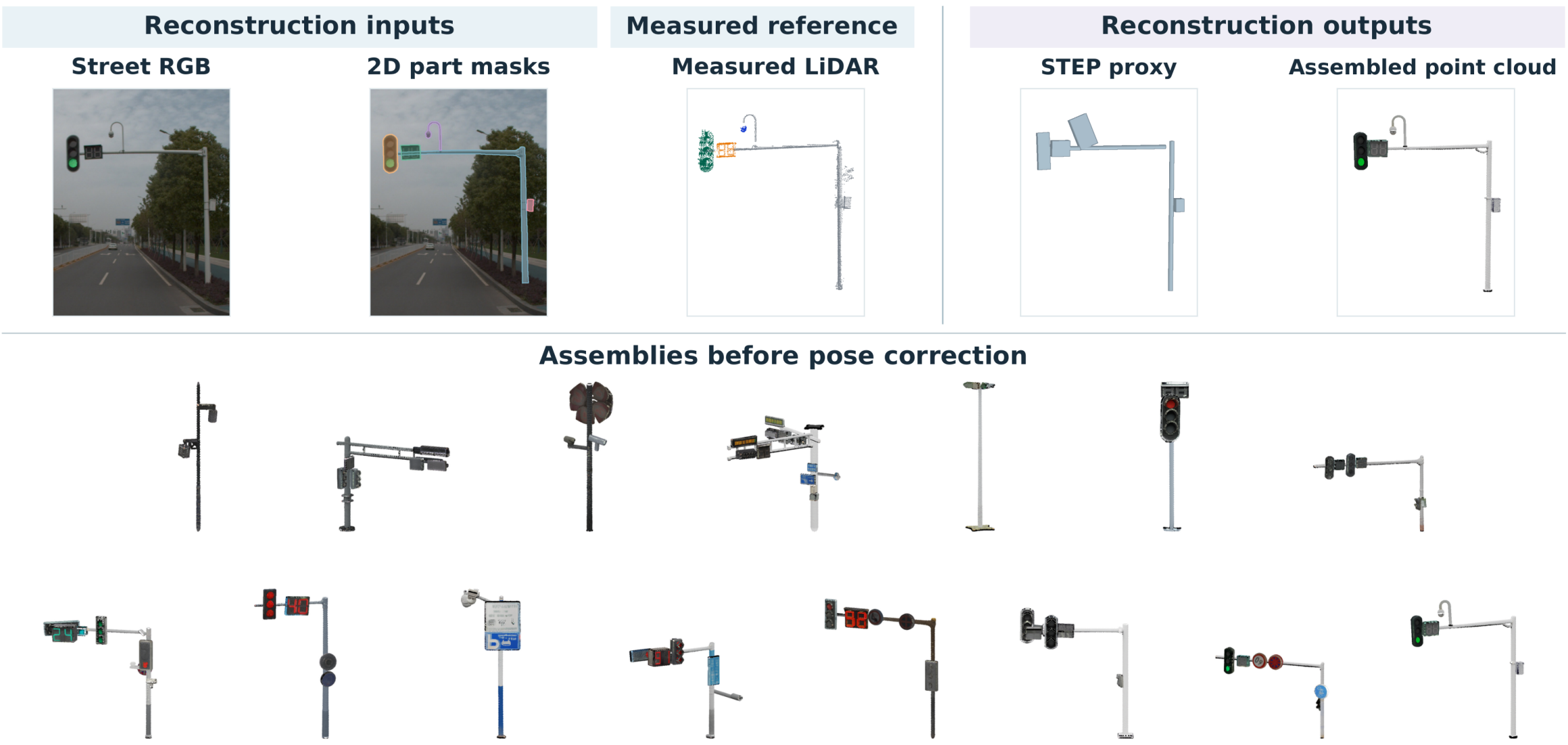

*Fig. 3.* Top row, from left to right, the street-view image and visible masks used as inputs, the measured LiDAR reference for evaluation, a STEP proxy, and a colored point cloud of the assembly. The remaining rows show all 15 installations before agent-guided pose correction.

## 4.2. Registration and evaluation metrics

We register each reconstructed installation to its measured LiDAR point cloud as a whole. Using the registered geometry and the original street-view image, we assess overall shape, part geometry, assembly quality, and projection consistency.

*Registration.* We estimate one similarity transformation per installation to account for differences in scale and pose while preserving relative mounting positions. We estimate rotation, translation, and scale from point correspondences (Umeyama, 1991). Our reference length $L$ is the largest axis-aligned span of the measured point cloud. We sample 200,000 points uniformly by surface area from each triangle mesh. For scoring, we downsample both the predicted and measured point clouds using a voxel edge length of $0.002L$. The coarser setting of $0.004L$ is reserved for sensitivity checks. We retain the smallest 90% of nearest-neighbor distances in each direction to compute the bidirectional trimmed root mean square error. The geometry and contact metrics below use the registration of the entire installation.

*Overall geometric accuracy.* Following bidirectional surface evaluation (Jensen et al., 2014) and precision–recall evaluation (Knapitsch et al., 2017), we normalize the bidirectional Chamfer distance (CD) by the installation span and compute the F-score at a tolerance of 1% of that span (F@1%). Let $G$ denote all measured points, $P$ the aligned predictions, and $P_{\text{obs}}$ the predictions visible from the observation direction. We take the direction from the original observation center recorded by the inertial navigation system to the measured point cloud centroid and denote their distance by D. In the forward hemisphere we bin azimuth and elevation at 0.004L/D radians, retaining predictions within 0.006L of the nearest radial depth in each bin. We write $d(x, S)$ for the nearest-neighbor distance from point $x$ to point set $S$. The normalized distance is

$$\text{CD}_{\text{obs}} = \frac{1}{2L}\left(\frac{1}{|P_{\text{obs}}|}\sum_{p \in P_{\text{obs}}} d(p, G) + \frac{1}{|G|}\sum_{g \in G} d(g, P_{\text{obs}})\right).$$

At distance tolerance $\tau$, precision, recall, and their harmonic mean (the F-score) are given by

$$p_\tau = \frac{|\{p \in P_{\text{obs}} : d(p, G) \leq \tau\}|}{|P_{\text{obs}}|}, \qquad r_\tau = \frac{|\{g \in G : d(g, Q) \leq \tau\}|}{|G|},$$

$$F_\tau = \frac{2 p_\tau r_\tau}{p_\tau + r_\tau}.$$

For the entire installation, we set $Q = P_{\text{obs}}$ and $\tau = 0.01L$. Precision is zero if there are no visible predicted points. If precision and recall are both zero, we set the F-score to zero.

*Part-level geometric accuracy.* After registration, we remove the support structure and replace $G$ and $P$ with the measured and predicted point clouds of individual attachments, respectively. We use $Q = P$ for recall and retain $P_{\text{obs}}$ for precision. At each distance tolerance ($0.01L$ and $0.02L$), we use the Hungarian algorithm to maximize the sum of F-scores over one-to-one matches and retain only positive-score pairs. Averaging over attachments with measured points gives Part-F@1% (P1) and Part-F@2% (P2) for each installation. We exclude attachments without measured points, assign zero to unmatched measured attachments, and impose no separate penalty for surplus predictions.

*Assembly quality.* P1 and P2 reflect both surface and relative placement errors but can miss local gaps or interpenetration. We evaluate part accuracy on 71 attachments with measured points and check contact for all 74 attachments predicted by PASAR-3D. Let $A$ be the set of predicted attachments and $d_j$ the minimum surface distance between attachment $j$ and the predicted support structure. Let $V_j$ and $V_H$ denote the respective sets of surface voxels occupied by the attachment and support on a common grid. The effective contact rate is

$$\text{Contact} = \frac{1}{|A|} \sum_{j \in A} \mathbf{1}\left[d_j \leq 0.005L \ \wedge \ |V_j \cap V_H|/|V_j| \leq 0.05\right].$$

We count a contact as effective if the minimum surface distance is at most $0.005L$ and the shared voxels account for at most 5% of the surface voxels of the attachment. For unlabeled parts, we identify the part with the most surface voxels as the support structure, breaking ties by selecting the part with the larger span.

*Projection consistency.* We project the attachments into the input view using the camera for each configuration. We compute IoU between each attachment’s full projected silhouette $\widehat{M}_j$ and the manual mask $M_j$ and average over attachments within each installation. This differs from the occlusion-aware visible IoU used for placement.

$$\text{IoU}_j = \frac{|\widehat{M}_j \cap M_j|}{|\widehat{M}_j \cup M_j|}.$$

We first aggregate results within each installation and then give all 15 installations equal weight. Registration residuals serve only as diagnostics. All tabulated metrics except lengths are percentages.

# 5. Experiments

## 5.1. Experimental design and settings

The selection of the 15 installations described in Section 4.1 took into account differences in support structure, functional components, and spatial layout. The sample includes straight-pole traffic signal installations, high-mast lighting installations, cantilevered traffic signal installations, and multi-arm installations with several types of equipment. Of 74 functional attachments, 71 had corresponding LiDAR measurements. We used one undistorted street-view image per installation for reconstruction and the measured LiDAR point clouds as an independent reference for offline evaluation.

We compared representative whole-object and part-level reconstruction methods to assess the recovery of overall shape and individual components. Because part geometry varies across generators, we also compared assembly methods starting from the same SAM 3D parts and poses. We examined the roles of the main modules in an ablation study and compared free-form and constrained assembly across four models to assess how geometric constraints affect assembly performance.

We used a pretrained SAM 3D model with fixed weights for part generation. For a subset of runs, the logs document the use of an NVIDIA GeForce RTX 4090 D GPU and PyTorch 2.5.1 (CUDA 12.1). Each external reconstruction method ran once per installation with a fixed random seed. Except in the comparison across models, GPT-6.2 Sol guided local pose correction.

## 5.2. Comparison of 3D reconstruction methods

We compared PASAR-3D with three whole-object methods (TRELLIS, Hunyuan3D-2.1, and SAM 3D) and three part-level methods (PartPacker, PartCrafter, and OmniPart). Table 1a reports reconstruction accuracy for all seven methods.

*Table 1a.* Overall and part-level reconstruction accuracy

| Method | Overall geometry | | Part geometry | |
| --- | --- | --- | --- | --- |
| | CD ↓ | F@1% ↑ | P1 ↑ | P2 ↑ |
| TRELLIS | 3.560 | 32.90 | — | — |
| Hunyuan3D-2.1 | **1.498** | 50.93 | — | — |
| SAM 3D (whole object) | 2.151 | 39.96 | — | — |
| PartPacker | 2.794 | 39.07 | 17.86 | 30.56 |
| PartCrafter | 3.984 | 34.42 | 11.28 | 18.71 |
| OmniPart | 3.007 | 35.98 | 21.66 | 38.12 |
| PASAR-3D | 1.626 | **54.12** | **34.62** | **55.67** |

### *Quantitative results*

Hunyuan3D-2.1 achieved the lowest CD (1.498%), followed by PASAR-3D (1.626%). PASAR-3D achieved the highest F@1% (54.12%). Slender poles and arms dominate the geometry of these installations, and the attachments account for a relatively small surface area. Accurate recovery of the supports can therefore yield high overall scores even when some attachments are missing or fused.

PASAR-3D achieved P1 and P2 scores of 34.62% and 55.67%, respectively, outperforming the other part-level methods at both tolerances. A mask locates an attachment and outlines its visible shape in the image but provides limited information on mounting depth. Using the support surface as a reference helps reduce relative placement errors among independently generated parts.

## *Qualitative results*

Figure 4 shows reconstructions and local geometric details for four types of road furniture.

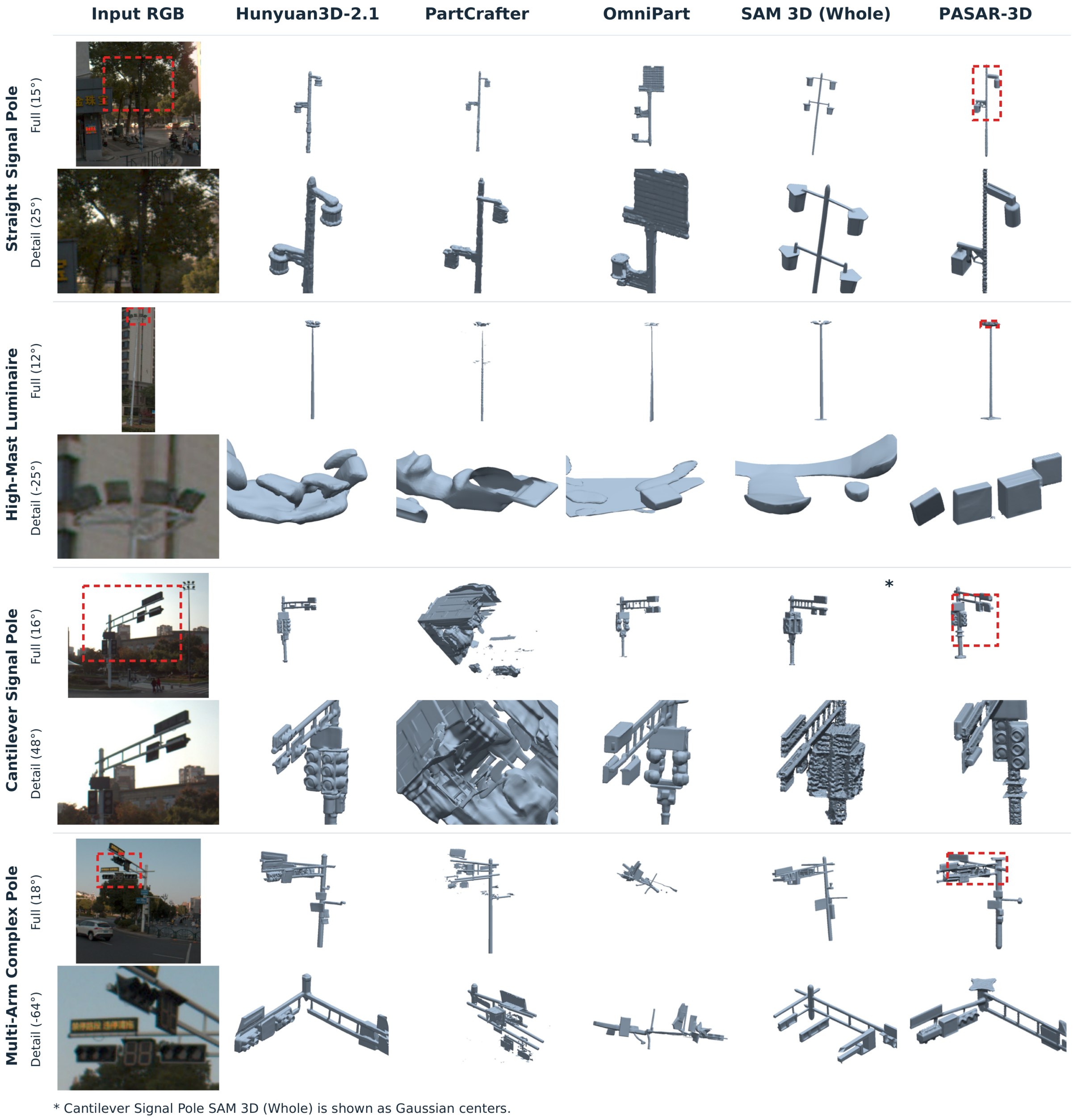

*Fig. 4.* Reconstructions of four types of road furniture. Within each row, all 3D renderings share the same viewpoint and crop. The original image is shown for reference. The whole-object SAM 3D result for the cantilevered installation is shown as Gaussian centers. The PASAR-3D column shows skeleton-guided assemblies. A few isolated points are hidden in the high-mast close-up for display.

In the straight-pole traffic signal example, the tree canopy and background clutter obscured the outlines of some signal heads and support arms. OmniPart produced a broad plate in this region with indistinct boundaries between heads and arms. PASAR-3D recovered the individual heads separately and used the arm positions to reconstruct their mounting arrangement.

For the high-mast lighting installation, both Hunyuan3D-2.1 and PASAR-3D recovered the overall outline of the pole and the lights at its top. The close-up shows that Hunyuan3D-2.1 joined adjacent luminaire housings into a continuous surface, whereas PASAR-3D preserved their individual shapes. Reconstructions with similar overall geometric accuracy can thus differ considerably in the completeness and distinguishability of functional components.

Attachments were more densely distributed on the cantilevered and multi-arm installations. Mutual occlusion in the image made their layout harder to recover. Oblique views revealed fused attachments, missing structures, and misplaced parts in some competing reconstructions. By restricting the mounting region of each attachment, the pole-and-arm skeleton helped preserve the order of signal groups along the arms and their positions relative to the supports.

## 5.3. Comparison of assembly methods

We compared PASAR-3D with direct placement, REPARO-style optimization, and REST3D using the same initial SAM 3D parts and poses. Direct placement preserves the initial poses. Following REPARO (Han et al., 2025), the REPARO-style baseline optimizes the image layout to adjust part positions and scales. REST3D (Ma et al., 2026) uses support relationships and physics simulation to optimize the 3D layout. PASAR-3D uses the pole-and-arm skeleton and image observations to jointly estimate mounting positions, orientations, and scales, then refines poses through agent-guided local correction.

To standardize initialization, we supplied our adaptation of REST3D with the same part masks and initial geometry as PASAR-3D. GPT-6.2 Sol inferred support relationships, and Isaac Gym performed local and global physical optimization. The simulation did not explicitly model rigid fasteners such as bolts.

*Table 1b.* Reconstruction accuracy with the same initial parts

| Assembly method | P1 ↑ | P2 ↑ |
| --- | --- | --- |
| Direct placement | 17.74 | 34.53 |
| REPARO-style | 12.21 | 25.00 |
| REST3D | 9.05 | 15.32 |
| PASAR-3D (full) | **34.62** | **55.67** |

### *Quantitative results*

With the same initial parts, PASAR-3D achieved P1 and P2 scores of 34.62% and 55.67%, respectively (Table 1b). These scores exceeded those for direct placement by 16.88 and 21.14 percentage points, respectively. P2 increased for 13 installations and decreased for two. Both REPARO-style and REST3D had lower mean P1 and P2 scores than direct placement.

Brackets and clamps usually secure functional attachments to the surfaces of poles and arms, restricting where they can be mounted. Image layout optimization can improve agreement with the image while leaving depth along the viewing ray ambiguous. Physics-based assembly relies largely on gravity and contact to find stable poses. In the absence of fasteners, it may fail to keep suspended devices in place. PASAR-3D confines each attachment to the vicinity of its supporting segment, limiting the effect of monocular depth ambiguity on assembly.

### *Qualitative results*

Figure 5 compares three assembly methods on a straight-pole traffic signal installation and a high-mast lighting installation.

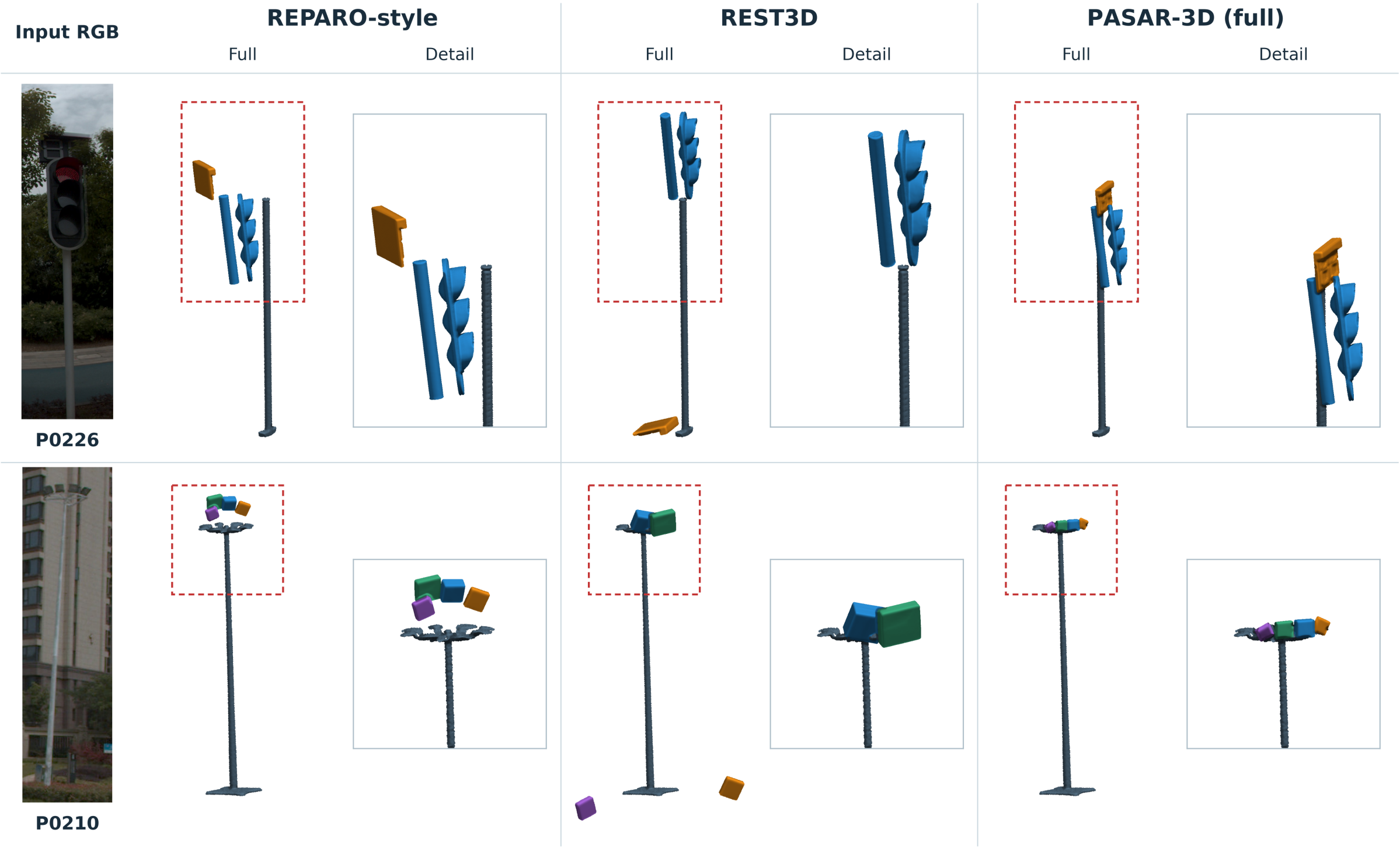

*Fig. 5.* Overall and detailed views of P0226 and P0210 assembled from the same initial parts using three methods. The REST3D simulation did not explicitly model rigid fasteners.

For the straight-pole installation, REPARO-style optimization reproduced the arrangement of signal housings in the input view, but a side view revealed clear gaps between the housings and the pole. Some heads fell from their mounting positions during physical optimization with REST3D. PASAR-3D used contact between the pole surface and the housings to recover their mounting heights and relative positions more closely.

In the high-mast example, the luminaires formed a spatially coordinated arrangement around the support at the top. REPARO-style optimization displaced some luminaires, and some lights fell to the ground in REST3D. PASAR-3D largely preserved the arrangement of the luminaires and their connections to the support.

## 5.4. Ablation study

We used direct placement of the SAM 3D parts as the baseline and compared PASAR-3D configurations that differed in calibration, attachment localization and placement selection, tight-crop reconstruction, and pose correction. Table 2 reports the configurations and metrics. Figure 6 shows representative reconstructions.

*Table 2.* Ablation study of PASAR-3D

| JC | OJP | TCR | AGPC | P1 ↑ | P2 ↑ | Contact ↑ | IoU ↑ |
|---|---|---|---|---|---|---|---|
| ✗ | ✗ | ✗ | ✗ | 17.74 | 34.53 | 18.78 | 53.85 |
| ✗ | ✓ | ✓ | ✗ | 28.56 | 43.48 | 87.49 | 63.44 |
| ✓ | ✗ | ✓ | ✗ | 22.67 | 40.29 | 85.94 | 25.96 |
| ✓ | ✓ | ✗ | ✗ | 31.24 | 50.25 | **99.05** | 76.07 |
| ✓ | ✓ | ✓ | ✗ | 31.76 | 52.22 | **99.05** | 77.37 |
| ✓ | ✓ | ✓ | ✓ | **34.62** | **55.67** | 93.60 | **81.19** |

A check mark indicates an enabled module and a cross a disabled one. JC, OJP, TCR, and AGPC denote Joint Calibration, Occlusion-Aware Joint Placement, Tight-Crop Reconstruction, and Agent-Guided Pose Correction. The third configuration replaces proposal generation and joint placement with radial first-contact placement. Bold indicates the best score in each column. Contact is the effective contact rate. Projection IoU uses the camera for each configuration.

### *(1) Joint Calibration (JC)*

With AGPC disabled, enabling the calibration procedure increased P2 from 43.48% to 52.22% and projection IoU from 63.44% to 77.37%. Thirteen installations used the single-support branch, which updated camera extrinsics for 12 of them. P031 retained its existing translation calibration for the support and the segment assignments of two lights. For P0174 (second row of Fig. 6), the solver jointly adjusted arm pose and camera extrinsics.

### *(2) Occlusion-Aware Joint Placement (OJP)*

First-contact placement translates each attachment radially at its initial orientation and unit scale until it touches the support. If it never makes contact, the solver selects the position with the smallest gap. This configuration achieved an effective contact rate of 85.94% and a projection IoU of 25.96%. Signal housings overlapped at the arm tip in the first row of Fig. 6. With pose and scale search, contact screening, and OJP, P2 increased from 40.29% to 52.22% and the effective contact rate reached 99.05%. The P2 gain of 11.93 percentage points reflects the combined changes in proposal generation and joint placement.

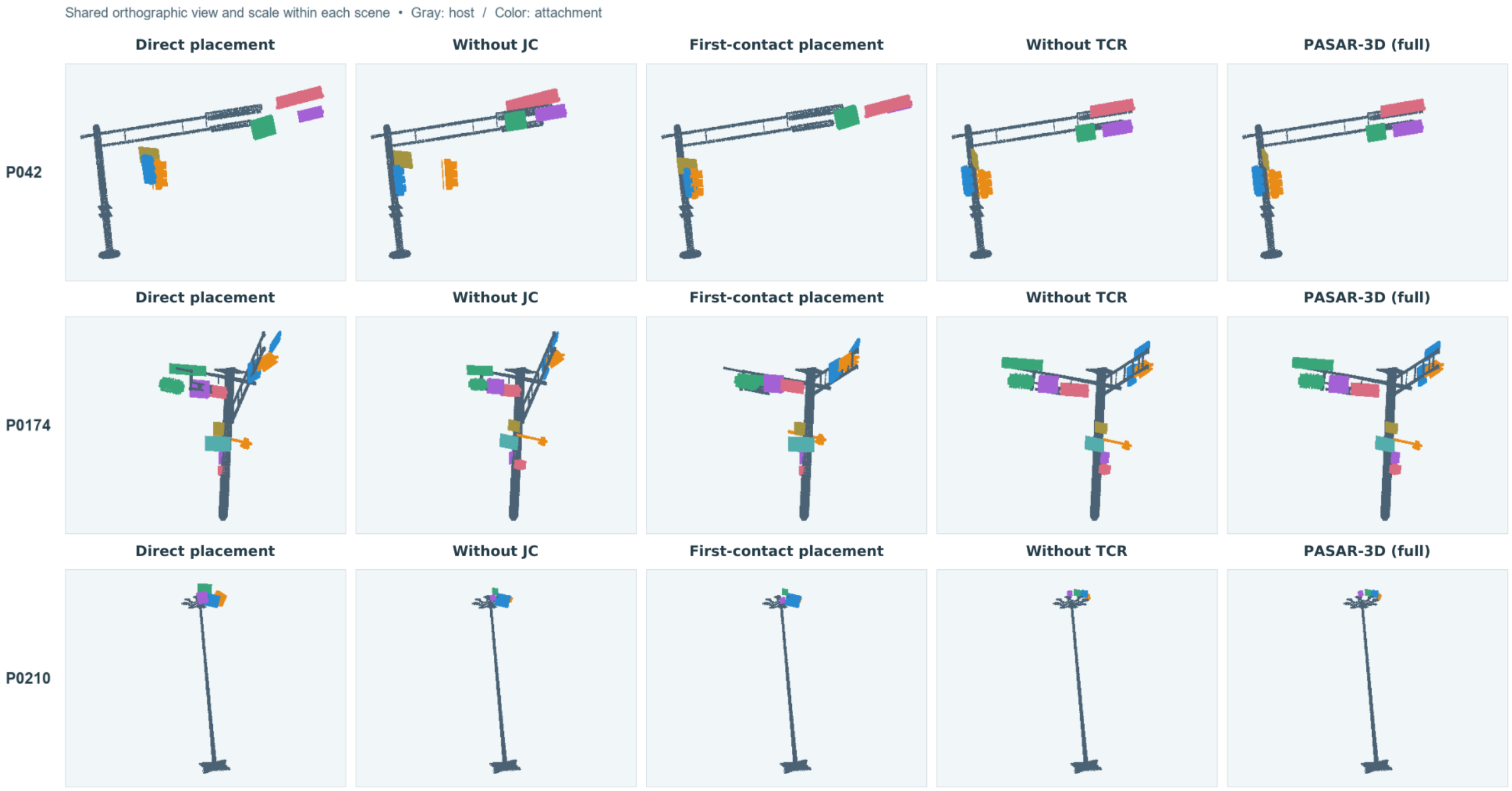

*Fig. 6.* Comparisons of calibration (JC), joint placement (OJP), and tight-crop reconstruction (TCR).
Renderings in each row share the same orthographic view and scale.
None of these three installations underwent subsequent pose correction (AGPC).

### *(3) Tight-Crop Reconstruction (TCR)*

With JC and OJP enabled and AGPC disabled, adding TCR increased P2 from 50.25% to 52.22% and projection IoU from 76.07% to 77.37%. Tight cropping increased the relative size of small attachments in the input. TCR replaced eight attachments across five installations. P2 rose for three installations, fell for two, and was unchanged for ten. The increase of 33.29 percentage points for P045 contributed approximately 2.22 percentage points to the mean, exceeding the net gain of 1.97 percentage points.

### *(4) Agent-Guided Pose Correction (AGPC)*

The solver applied the actions selected by GPT-6.2 Sol to the post-TCR assembly using the replay procedure in Section 5.5. When each installation was registered separately before and after correction, P1 and P2 increased by 2.86 and 3.45 percentage points, respectively. Projection IoU rose from 77.37% to 81.19%.

The effective contact rate fell from 99.05% to 93.60%. Five attachments that had passed the effective contact check subsequently failed it, while one that had failed subsequently passed. The number passing the check fell from 73 to 69 out of 74. Moving some housings outward improved agreement with the image silhouette but could widen the gap to the reconstructed arm tip.

## 5.5. Agent-guided action selection and geometric constraints

We compared free-form and constrained assembly across four models using the same 15 installations and evaluation criteria. The workflows differed in the tools available, the search space, and the iteration procedure.

In free-form assembly, each model wrote an assembly program from the image and initial parts, with up to three iterations. All four constrained runs started from the same post-TCR assembly produced by PASAR-3D. For six attachments across five installations, we deterministically replayed the actions each model had previously selected using multiple rendered views and other attachments on the same support as references. For each model, we retained the previously determined final states of five attachments and recomputed the transformation for the sixth using its new geometry. We recorded contact and projection changes after replay without reselecting actions. The other ten installations remained unchanged.

*Table 3.* Free-form and constrained assembly across four models

| Model | P1 ↑ | | P2 ↑ | | Effective contact rate ↑ | |
|---|---|---|---|---|---|---|
| | Free-form | Constrained | Free-form | Constrained | Free-form | Constrained |
| GPT-6.2 Sol | 29.93 | 34.62 | 49.26 | 55.67 | 83.81 | 93.60 |
| DeepSeek-V4.1-Flash | 24.41 | 34.66 | 46.42 | 55.89 | 17.08 | 92.65 |
| GLM-5.3-Flash | 16.49 | 32.29 | 29.85 | 53.02 | 15.78 | 92.65 |
| Kimi-K3 | 22.90 | 32.39 | 40.82 | 52.85 | 75.75 | 92.65 |
| Mean (equal weights) | 23.43 | 33.49 | 41.59 | 54.36 | 48.10 | 92.89 |

### *(1) Assembly accuracy across models*

All four models achieved higher P1, P2, and effective contact rates under constrained assembly (Table 3). P2 ranged from 29.85% to 49.26% for free-form assembly and from 52.85% to 55.89% for constrained assembly.

Using the unrounded results and weighting the four models equally, we obtained gains in P1, P2, and the effective contact rate of 10.06, 12.77, and 44.79 percentage points, respectively, under constrained assembly. The range of P2 scores narrowed from 19.41 to 3.04 percentage points.

### *(2) Geometric constraints and connection quality*

In free-form assembly, GPT-6.2 Sol and DeepSeek-V4.1-Flash achieved P2 scores of 49.26% and 46.42%, respectively, a difference of only 2.84 percentage points (Fig. 7(b)). Their effective contact rates differed markedly at 83.81% and 17.08%, respectively. Because the contact region is usually small, much of an attachment’s surface can agree with the measured point cloud even when a local gap separates it from the support.

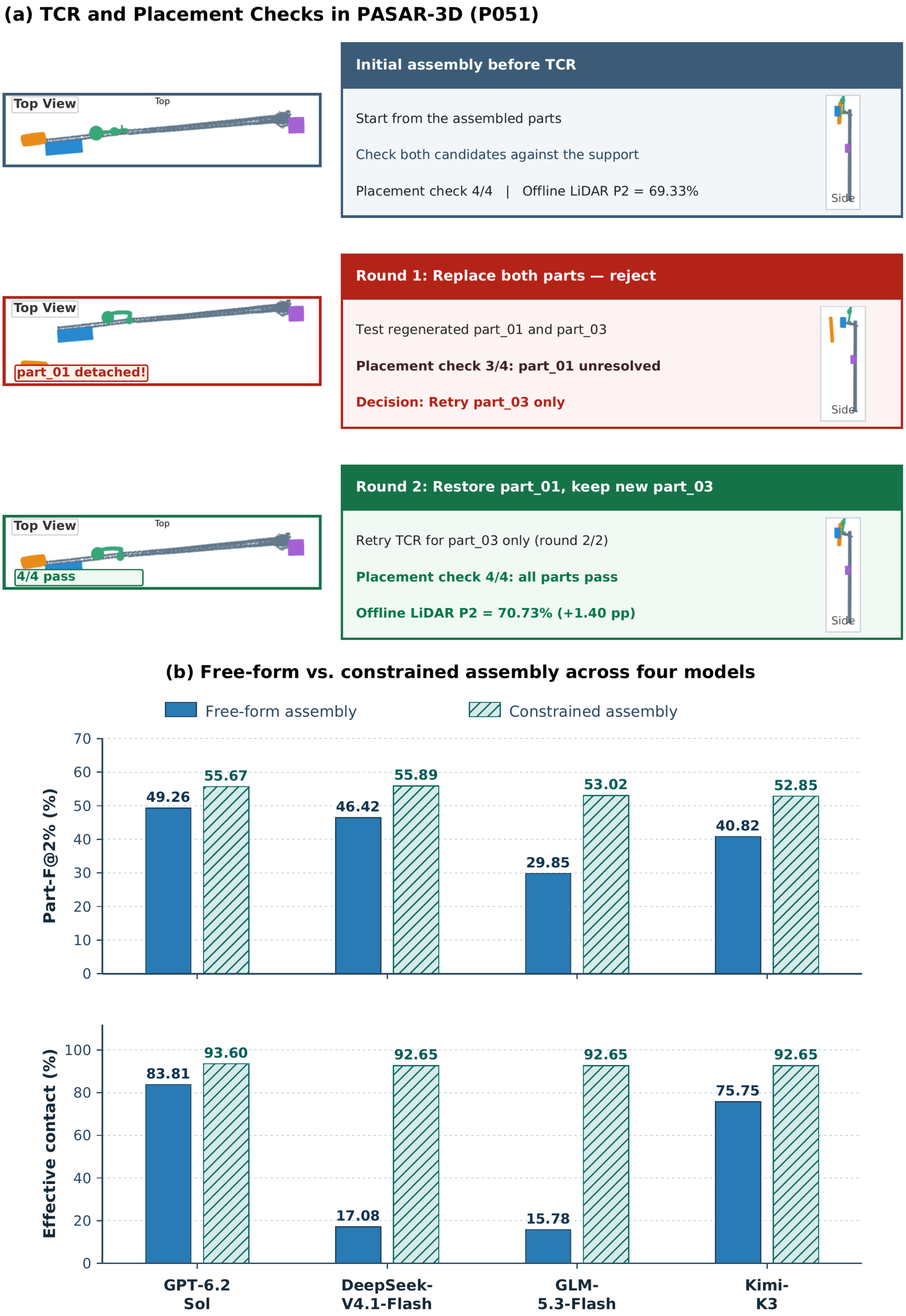

*Fig. 7.* (a) Placement checks against the support and offline evaluation of TCR on P051 before pose correction. (b) P2 and effective contact rates for the four models under free-form and constrained assembly (Table 3).

Effective contact rates ranged from 92.65% to 93.60% under constrained assembly. A separate placement check during TCR requires an attachment to fit against the support surface or reach the forward limit, with a minimum gap no greater than 0.5% of the solver length scale. In P051 (Fig. 7(a)), three of four attachments passed after the first round of two replacements. All four passed after we restored the original part for the attachment that failed the check. P2 was 69.33% before TCR and 70.73% afterward. These scores were computed offline and did not inform replacement decisions.

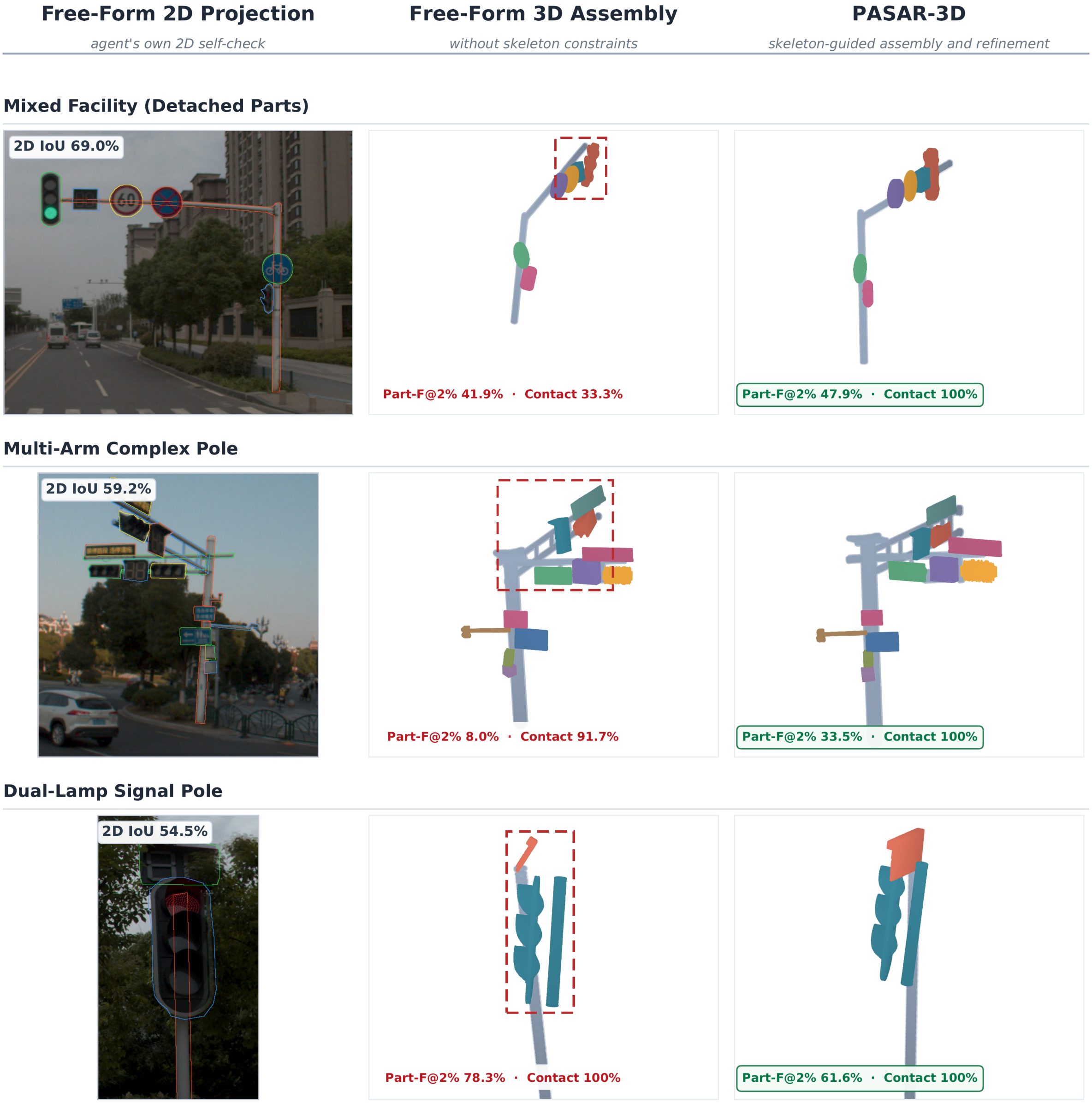

*Fig. 8.* Free-form and constrained assembly (PASAR-3D) with GPT-6.2 Sol.

In the first two examples in Fig. 8, constrained assembly yielded higher P2 scores (47.9% and 33.5%) than free-form assembly (41.9% and 8.0%, respectively). In the third example, both workflows achieved 100% effective contact, but free-form assembly scored higher on P2 (78.3% versus 61.6%). None of the three examples underwent subsequent pose correction. The left column shows each free-form assembly’s projection self-check.

*(3) Local pose correction and registration*

After TCR and before pose correction, the common constrained assembly scored 31.76% on P1 and 52.22% on P2. When we registered the installations separately before and after correction, all four models exceeded 31.76% on P1 and 52.22% on P2 after correction.

Moving an attachment can change the transformation estimated for the entire installation and thus affect scores for other attachments. We held the pre-correction transformation fixed and repeated one-to-one matching after correction. In the order shown in Table 3, P2 was 53.75%, 53.30%, 51.71%, and 51.95%. Relative to the initial 52.22%, P2 increased for GPT-6.2 Sol and DeepSeek-V4.1-Flash and decreased slightly for GLM-5.3-Flash and Kimi-K3. The estimated benefit of local correction thus depends on the registration protocol.

## 5.6. Part size and reconstruction accuracy

We measured relative part size as the visible mask area of each part divided by the area of the union of all masks for the installation. The four groups (below 4%, 4% to below 8%, 8% to 15% inclusive, and above 15%) contained 14, 17, 19, and 21 attachments, respectively. Figure 9 shows the mean F-score across attachments in each group.

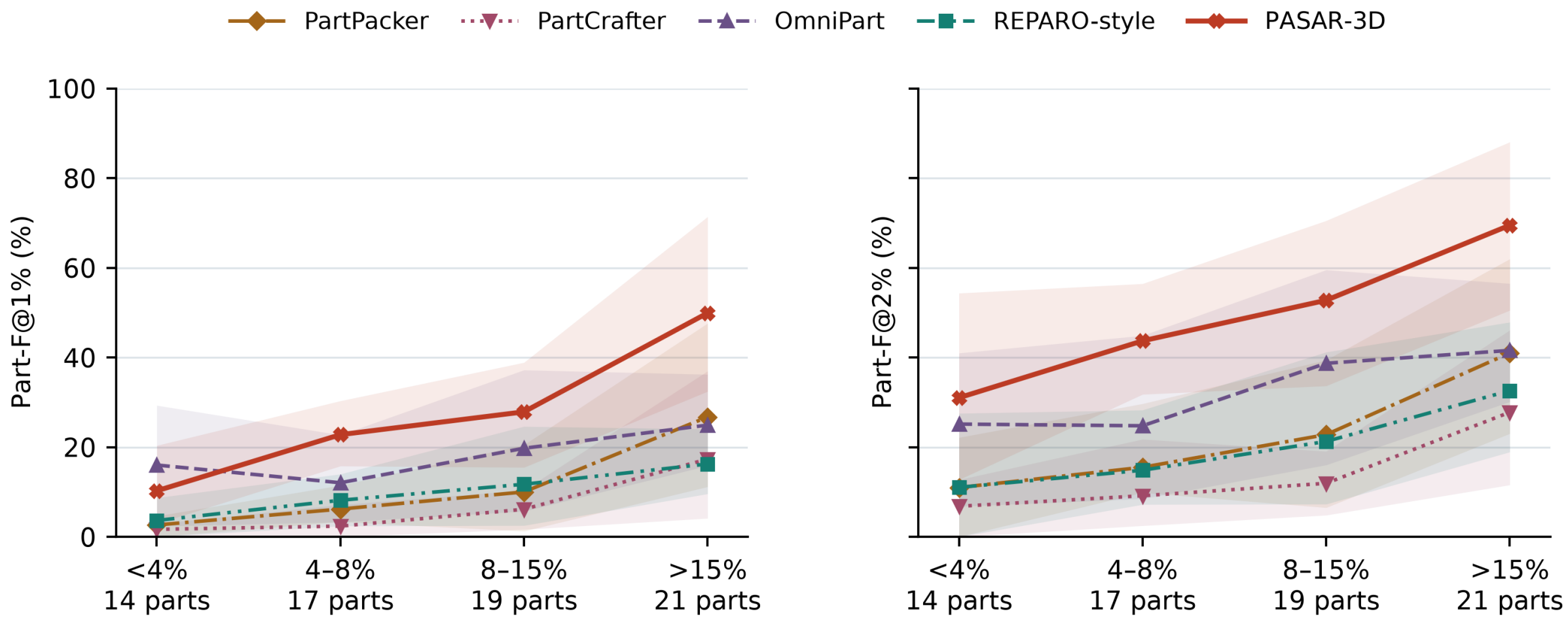

*Fig. 9.* Reconstruction accuracy by relative part size. Each attachment has equal weight within its group. The distance tolerance is 1% or 2% of the span of the corresponding installation. PASAR-3D results include pose correction guided by GPT-6.2 Sol. Shading indicates 95% confidence intervals from 1,000 bootstrap resamples of installations.

Accuracy generally increased with visible area fraction across methods (Fig. 9). Larger parts offer clearer outlines and local texture, which help recover their shape. At the 2% distance tolerance, PASAR-3D had the highest mean score in all four groups. Its lead was largest for parts with a visible area fraction above 15%.

For parts below 4%, PASAR-3D scored lower than OmniPart on P1 (10.25% versus 16.00%) and higher on P2 (31.01% versus 25.13%). Both tolerances depend on the span of the entire installation. The difference between them can be large relative to a small light, so a slight displacement can change the match status of many surface points. The confidence intervals for the two methods overlapped in this group. Recovering the fine geometry of small attachments from one image remains difficult.

## 5.7. Accuracy of spatial dimensions given total height

Digital asset management and traffic simulation require physical dimensions as well as geometric models. To assess how well the assembly methods recover spatial structure, we evaluated the 3D spacing between attachments, mounting height, vertical extent of individual attachments, and horizontal extent of the installation.

Monocular reconstruction leaves absolute scale undetermined. For the separate analysis in Table 4, we used manual part correspondences and uniformly scaled each reconstruction to the measured total height of the installation. We computed each height as the range of Z coordinates in the corresponding point cloud. We applied no further rotation or registration. Given the measured height $H_{\mathrm{gt}}$ and reconstructed height $\widehat{H}$, the scale factor is

$$s = \frac{H_{\mathrm{gt}}}{\widehat{H}}$$

For attachments $i$ and $j$, let $d_{ij}$ denote the measured distance between their centroids and $\hat{d}_{ij}$ the reconstructed distance before scaling. The absolute error in 3D spacing is

$$E_{ij} = |s\hat{d}_{ij} - d_{ij}|$$

For each point cloud, we use the lowest point of the entire installation as the elevation datum. We compute each attachment’s centroid as the arithmetic mean of the coordinates of its points. Mounting height is the elevation of this centroid. Vertical extent is the elevation difference between the highest and lowest points of an attachment. Horizontal extent is the diagonal length of the axis-aligned bounding rectangle of the entire point cloud projected onto the XY plane. We normalized spacing and horizontal extent errors by the corresponding measured lengths and mounting height errors by the measured total height. The analysis covered 70 attachments and 156 pairs. Attachment 7 of P000 had only one measured point and contributed to P1 and P2 but was excluded from the per-attachment and pairwise spacing statistics in Table 4. We averaged errors within each installation and then weighted all 15 installations equally.

*Table 4.* Errors in spatial dimensions recovered by different assembly methods

| Method | Spacing (cm) | Relative error | Mounting height (cm) | Relative error | Vertical extent (cm) | Horizontal extent (cm) | Relative error |
| --- | --- | --- | --- | --- | --- | --- | --- |
| REPARO-style | 116.0 | 45.5% | 27.0 | 4.1% | 13.6 | 319.7 | 67.7% |
| REST3D | 345.7 | 216.2% | 349.2 | 49.3% | 28.3 | 440.9 | 88.8% |
| PASAR-3D | **26.9** | **9.5%** | **18.4** | **2.7%** | **9.6** | **66.9** | **18.0%** |

PASAR-3D had the lowest mean error for every dimension (Table 4). Compared with REPARO-style optimization, it reduced the error in 3D spacing from 116.0 cm to 26.9 cm and the relative error from 45.5% to 9.5%. The error in horizontal extent decreased from 319.7 cm to 66.9 cm and the relative error from 67.7% to 18.0%.

The mean absolute error in vertical extent was 13.6 cm for REPARO-style optimization and 9.6 cm for PASAR-3D. The difference was smaller than those for 3D spacing and horizontal extent.

In REST3D, some lights fell during physical optimization (Fig. 5). This disrupted the layout and increased errors in mounting height and 3D spacing.

# 6. Conclusions and future work

We presented PASAR-3D, a generative approach to single-image part-level 3D reconstruction of road furniture. To recover spatial relationships among independently generated parts, PASAR-3D combines a geometric solver and an LLM-based agent through a common pole-and-arm skeleton. The solver uses support relationships to jointly estimate mounting positions and orientations. The agent identifies local defects and guides pose correction using the street-view image, rendered views, and the mounting arrangements of other devices on the same support.

In a part-level evaluation against measured LiDAR point clouds, PASAR-3D achieved a mean part F-score of 55.67% at a 2% distance tolerance, 21.14 percentage points above direct placement of the same initial SAM 3D parts. Averaged across the four models, part-level accuracy and the effective contact rate were both higher with constrained assembly than with free-form assembly. Future work will address automatic extraction of functional components under severe occlusion and recovery of missing connections.